\ifdefined\pdfminorversion\pdfminorversion=7\relax\fi
\documentclass[10pt,twocolumn,letterpaper]{article}
\usepackage[T1]{fontenc}
\usepackage[textwidth=6.875in,textheight=8.875in,top=1in,columnsep=0.3125in]{geometry}
\usepackage{times}
\usepackage{amsmath,amssymb}
\usepackage{graphicx,booktabs,multirow,array}
\usepackage{algorithm,algpseudocode}
\usepackage{microtype}
\usepackage{titlesec,enumitem,xcolor,flushend}
\usepackage[font=small,labelsep=period]{caption}
\usepackage[numbers,sort&compress]{natbib}
\definecolor{linkblue}{rgb}{0.21,0.49,0.74}
\usepackage[colorlinks,allcolors=linkblue,pagebackref,breaklinks,pdfusetitle]{hyperref}

\titleformat{\section}{\large\bfseries}{\thesection.}{0.5em}{}
\titleformat{\subsection}{\fontsize{11}{13}\selectfont\bfseries}{\thesubsection.}{0.5em}{}
\titlespacing*{\section}{0pt}{10pt plus 2pt minus 2pt}{7pt}
\titlespacing*{\subsection}{0pt}{8pt plus 2pt minus 2pt}{5pt}
\titlespacing*{\paragraph}{0pt}{6pt plus 1pt minus 1pt}{0.6em}
\setlist[enumerate]{noitemsep,leftmargin=*,topsep=3pt}
\renewenvironment{abstract}
  {\par\centerline{\large\bfseries Abstract}\vspace{9pt}\itshape\noindent\ignorespaces}
  {\par\vspace{7pt}}

\newcommand{\papertitle}{DoS-VLA: Distilling Optimized Safety Policies\texorpdfstring{\\}{ }into Vision-Language-Action Models}
\newcommand{\authorsep}{\texorpdfstring{\quad}{, }}
\newcommand{\paperauthors}{%
  Diyuan Hou\authorsep Yifan Tang\authorsep Zhicheng Li\authorsep
  {MingMing Yu}\authorsep
  {Yuxin Lin}%
  \texorpdfstring{\\[2pt]}{, }%
  {Jiabin Lou}\authorsep
  {Jie Luo}\authorsep
  {Zhaoxin Fan}\authorsep
  {Wenjun Wu}}
\title{\papertitle}
\author{\paperauthors}
\date{}
\hypersetup{pdfsubject={Research preprint}}

\begin{document}
\raggedbottom
\twocolumn[{%
  \begin{minipage}{\textwidth}
    \centering
    {\Large\bfseries \papertitle\par}
    \vspace{10pt}
    {\large\hypersetup{urlcolor=black}\paperauthors\par}
    \vspace{4pt}
    {\small Beihang University\par}
    \vspace{10pt}
    \captionsetup{type=figure,labelfont=bf}
    \includegraphics[width=\linewidth]{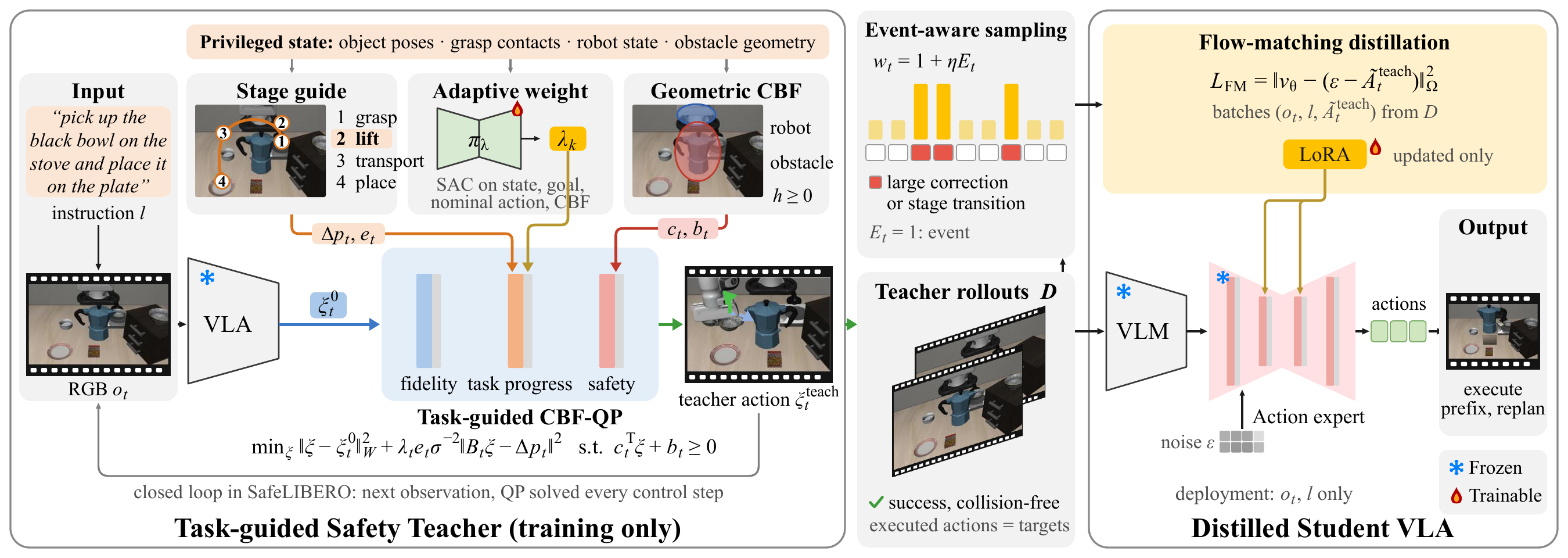}
    \caption{\textbf{Overview of DoS-VLA.} DoS-VLA uses stage-conditioned goals and a learned guidance weight to refine nominal VLA actions through a CBF-constrained safety teacher. Successful, collision-free teacher executions are distilled through event-aware sampling and masked flow matching into a student that operates without privileged geometry or online teacher corrections.}
    \label{fig:architecture}
    \vspace{6pt}
  \end{minipage}
}]
\begin{abstract}
Vision-Language-Action (VLA) models have demonstrated strong capabilities in robotic manipulation, but ensuring safety while maintaining task performance remains challenging. Existing runtime safety filters typically enforce geometric constraints by minimizing deviations from nominal actions, yet lack explicit guidance for advancing the task when those actions are obstructed. To address this limitation, we propose DoS-VLA, a two-stage framework comprising task-guided safety teacher construction and event-aware policy distillation. In the first stage, the teacher incorporates stage-dependent geometric goals into a control barrier function-based quadratic program to promote task progress under safety constraints. A reinforcement learning policy adaptively adjusts the guidance strength to balance adherence to nominal actions with progress toward these goals. In the second stage, event-aware flow matching distills the teacher's executed actions from successful, collision-free trajectories into a VLA student. The resulting student generates actions directly from observations and language instructions, without requiring privileged geometric information or online safety optimization.
On SafeLIBERO, the adaptive teacher achieves a $64.25\%$ safe success rate (SSR) across 32 task--level configurations. Event-aware sampling achieves $66.94\%$ student SSR, compared with $64.50\%$ for uniform sampling, while attaining an $81.00\%$ task success rate.
\end{abstract}
\section{Introduction}
\label{sec:intro}
Vision-Language-Action (VLA) models have demonstrated considerable potential for general-purpose robotic manipulation by mapping visual observations and natural language instructions directly to robot actions~\cite{rt2,openvla,pi0,pi05}. Large-scale cross-embodiment datasets and generalist policies have further improved the transfer of manipulation skills across tasks and robotic platforms~\cite{openx,octo}. Alongside these advances, deploying VLA policies in physical environments calls for careful consideration of interaction safety. Robot learning systems must account for safety constraints during training and deployment~\cite{saferobotics,saferlreview}, particularly when manipulation involves obstacles, fragile objects, or restricted workspaces. Ensuring collision avoidance without compromising task completion therefore remains an important challenge for deploying VLA policies.

Existing approaches to VLA safety can be broadly divided into policy-level safety alignment and runtime action filtering. Policy-level safety alignment incorporates safety objectives or constraints into policy optimization. For example, SafeVLA~\cite{safevla} uses constrained reinforcement learning to improve task performance while limiting safety violations. SafeDojo~\cite{safedojo} uses an interactive world model to estimate task rewards and safety costs for imagined rollouts, which guide policy updates through constrained reinforcement learning. Runtime action filtering adjusts the actions of a pretrained policy during execution according to explicit safety constraints, as exemplified by the geometric safety layer in AEGIS~\cite{vlsa}. Despite these advances, maintaining task progress when safety requirements conflict with nominal actions remains challenging. Related language-conditioned manipulation frameworks offer a useful perspective: VoxPoser~\cite{voxposer} constructs 3D value maps for motion planning, while ReKep~\cite{rekep} represents manipulation tasks through sequences of relational keypoint constraints. These designs motivate incorporating geometric task objectives into safety-constrained action selection to guide continued task progress.

However, incorporating geometric task objectives into action selection raises the question of how strongly they should influence the robot's behavior during execution. The appropriate balance between task-directed motion and nominal policy behavior may vary with manipulation stage, obstacle configuration, and execution progress, motivating adaptive guidance. The geometric and stage information used to construct this guidance may also be unavailable to the deployed VLA policy. These considerations motivate generating task-guided behavior under safety constraints using privileged information during training and transferring it to an observation-based policy, following the principles of policy distillation and privileged-teacher learning~\cite{policydistillation,learningbycheating}.

To this end, we propose \textbf{DoS-VLA} (\textbf{D}istilling \textbf{O}ptimized \textbf{S}afety Policies into \textbf{V}ision-\textbf{L}anguage-\textbf{A}ction Models), a two-stage framework comprising task-guided safety teacher construction and event-aware policy distillation. In the first stage, we construct a teacher that combines stage-dependent geometric goals with nominal-action tracking in a control barrier function-based quadratic program (CBF-QP). A reinforcement learning policy adapts the guidance strength to the current manipulation and safety context, balancing progress toward geometric goals with adherence to nominal actions. In the second stage, we distill the teacher's executed actions from successful, collision-free trajectories into a VLA student through event-aware flow matching~\cite{flowmatching,pi05}. Event-aware sampling emphasizes segments with substantial safety corrections or manipulation-stage transitions, directing training toward the teacher's responses during safety intervention and task progression. The resulting student generates actions directly from visual observations, language instructions, and proprioception, without privileged geometric information, explicit stage tracking, or online CBF-QP optimization.

We evaluate DoS-VLA on SafeLIBERO~\cite{vlsa}, a safety-oriented extension of LIBERO~\cite{libero}, covering 16 manipulation tasks under two obstacle difficulty levels. The task-guided teacher achieves an overall safe success rate of 64.25\%. For student distillation, event-aware sampling improves the aggregate test safe success rate from 65.94\% to 66.94\% relative to uniform sampling.

The main contributions of this work are summarized as follows:
\begin{enumerate}
\item We develop a task-guided safety teacher that integrates stage-conditioned geometric objectives with a pretrained VLA and CBF-constrained action selection, explicitly incorporating manipulation progress into the teacher's optimization objective.
\item We introduce an adaptive task-guidance mechanism that learns a state-dependent guidance coefficient to regulate the relative contributions of nominal-action preservation and task-directed motion without modifying the geometric safety constraints.
\item We propose an event-aware policy distillation framework that transfers executed teacher actions to a VLA student through flow matching, with increased sampling emphasis on safety interventions and manipulation-stage transitions, eliminating the need for privileged geometry and runtime safety optimization during deployment.
\end{enumerate}

\section{Related Work}
\label{sec:related}

\paragraph{Vision-Language-Action Models and Safety.} RT-1~\cite{rt1} demonstrates scalable language-conditioned robot control from large-scale demonstrations, while Octo~\cite{octo} provides an open-source generalist policy adaptable to new observation and action spaces. RT-2~\cite{rt2} and OpenVLA~\cite{openvla} adapt pretrained vision-language representations to robot action prediction, while $\pi_0$ and $\pi_{0.5}$~\cite{pi0,pi05} combine vision-language backbones with flow matching for continuous action generation. Building on these capabilities, safety-oriented learning methods incorporate execution risks into policy optimization. SafeVLA~\cite{safevla} formulates safety alignment as constrained reinforcement learning for long-horizon mobile manipulation. SafeDojo~\cite{safedojo} optimizes VLA policies within an interactive world model using separate task-success and contact-risk predictions. ShieldVLA~\cite{shieldvla} learns a visual reachability critic to gate policy updates between task optimization and safety recovery. Complementing policy alignment, SAFE~\cite{safe} detects task failures from internal VLA representations with conformally calibrated thresholds. DoS-VLA learns safety-related behavior from executed actions of a task-guided, geometrically constrained teacher, combining explicit constraints during supervision generation with direct VLA deployment.

\paragraph{Runtime Safety Filtering.} Runtime safety filtering adjusts nominal policy actions during execution according to explicit constraints. Shielding~\cite{shielding} corrects actions that would violate temporal-logic specifications, while predictive safety filtering~\cite{predictivesafetyfilter} uses model-based planning to assess and enforce constraint satisfaction. Control barrier functions (CBFs) provide a systematic foundation under appropriate modeling and feasibility conditions~\cite{cbf}, including geometric collision-avoidance formulations for ellipsoidal bodies~\cite{ellipsoidcbf}. AEGIS~\cite{vlsa} combines geometric reconstruction with a CBF-based quadratic program to filter pretrained VLA actions. Attention-guided filtering~\cite{attentionfilter} identifies the active manipulation target from internal VLA attention and tracks surrounding obstacles online. VLPSA~\cite{vlpsa} constructs Poisson safety functions to protect the robot body and grasped objects while tracking VLA-generated trajectories. DoS-VLA augments its CBF-constrained teacher with adaptively weighted, stage-dependent geometric goals to guide task progress during safety intervention.

\paragraph{Policy Distillation and Safety Transfer.}
Policy distillation~\cite{policydistillation} and privileged-teacher learning~\cite{learningbycheating} provide mechanisms for transferring expert behavior and privileged information into deployable policies. DAgger~\cite{dagger} addresses the mismatch between training and deployment state distributions by iteratively collecting expert labels on learner-induced states. RMA~\cite{rma} learns to infer privileged environmental representations from state--action histories, enabling deployment without direct access to those environmental factors. For visual navigation, privileged state-based CBF teachers have been distilled into RGB-based safety filters~\cite{distillcbf}. PACT~\cite{pact} transfers an implicit safety teacher derived from constraint gradients into diffusion policies through score distillation. LIMBO~\cite{limbo} uses learned barrier feedback to guide reinforcement learning for whole-body control. HapticVLA~\cite{hapticvla} transfers tactile-informed representations to a VLA student that operates from vision and proprioception without tactile sensing at deployment. DoS-VLA distills executed actions from successful, collision-free teacher trajectories through flow matching, using event-aware sampling to emphasize safety interventions and manipulation-stage transitions.

\section{Method}
\label{sec:method}
DoS-VLA first constructs a task-guided safety teacher and then distills its executed behavior into a vision-language-action (VLA) student (Fig.~\ref{fig:architecture}). The teacher combines a frozen VLA, stage-conditioned geometric goals, and a learned guidance coefficient within a control barrier function based quadratic program (CBF-QP). Successful, collision-free demonstrations train the student through event-aware flow matching. The student uses visual observations, language instructions, and proprioception available at deployment, while privileged object geometry and contact information are used only by the teacher.

\subsection{Task-Guided Safety Teacher}
\label{sec:teacher_model}
\label{sec:cbf_teacher}
Minimum-deviation safety filtering can restrict nominal motion without providing a direction for continued task progress. We introduce a stage-conditioned task objective into the teacher's action selection, allowing it to favor progress while respecting the modeled geometric constraint. The nominal VLA supplies a reference action, the task guide specifies a desired displacement, and the CBF-QP reconciles these preferences within the feasible action set.

The task guide tracks four stages: approach and grasp, lift, transport, and place. Task-specific rules use privileged object poses and grasp contacts to determine the current end-effector target $p_t^{\mathrm{goal}}$ and stage transitions. During approach, the target descends toward the source object as horizontal alignment improves. After grasping, the recorded end-effector--object offset converts object-position targets into end-effector targets for lifting, transport toward the destination, and placement. Contact hysteresis prevents isolated contact changes from triggering premature transitions. For tasks involving multiple objects, the guide maintains an active subgoal and advances when its completion condition is satisfied. 

Given the current end-effector position $p_t$, the desired displacement is
\begin{equation}
    \Delta p_t = (p_t^{\mathrm{goal}}-p_t)
    \min\!\left(1,\frac{r}{\|p_t^{\mathrm{goal}}-p_t\|_2+\epsilon}\right),
    \label{eq:goal}
\end{equation}
where $r=0.10\,\mathrm{m}$ bounds its magnitude and $\epsilon>0$ ensures numerical stability. Distant targets provide bounded directional guidance, while the displacement decreases near the target. A binary flag $e_t$ disables guidance when the current positional objective is complete. This displacement enters action selection as a soft objective, allowing geometric constraints to limit or redirect the requested motion.

The teacher uses an ellipsoidal CBF model~\cite{ellipsoidcbf,vlsa}. We approximate the end-effector assembly and obstacle by
\begin{equation}
    \mathcal E_i=\{p_i+Q_iq:\|q\|_2\leq1\},
    \qquad i\in\{e,o\},
    \label{eq:ellipsoid}
\end{equation}
where $p_i\in\mathbb R^3$ is the center and $Q_i$ is a symmetric positive-definite shape matrix. A unit auxiliary direction $z\in\mathbb S^2$ parameterizes a supporting plane of the end-effector ellipsoid. Its signed separation from the obstacle is
\begin{equation}
    h(x)=
    \frac{(p_o-p_e)^\top Q_e^{-1}z
    -\|Q_oQ_e^{-1}z\|_2-1}
    {\|Q_e^{-1}z\|_2},
    \label{eq:barrier}
\end{equation}
where $x$ comprises the ellipsoid configurations and auxiliary direction. For a fixed $z$, $h(x)\geq0$ is a sufficient separation condition under this geometric approximation. The direction evolves according to
\begin{equation}
    \dot z=(I_3-zz^\top)\nu,
    \label{eq:auxiliary_dynamics}
\end{equation}
which preserves $\|z\|_2=1$ in continuous time when initialized on the unit sphere. The virtual control $\nu\in\mathbb R^3$ adjusts the supporting plane and is not applied to the robot.

Let $\xi=[u_v^\top,u_\omega^\top,\nu^\top]^\top\in\mathbb R^9$ contain translational, rotational, and virtual controls, and let $\xi_t^0$ contain the scaled nominal motion and auxiliary controls. Under the adopted kinematics, $\dot h+\alpha h\geq0$ is affine in $\xi$, giving $c_t^\top\xi+b_t\geq0$, where $c_t$ contains the modeled derivative coefficients, $b_t=\alpha h(x_t)$, and $\alpha=10$. Let $B_t\in\mathbb R^{3\times9}$ map $\xi$ to the modeled one-step end-effector displacement in the same coordinate frame and control interval as $\Delta p_t$. The teacher solves
\begin{equation}
\begin{aligned}
    \xi_t^{\mathrm{teach}}=\arg\min_{\xi}\quad&
    \|\xi-\xi_t^0\|_W^2\\
    &+\frac{\lambda_t e_t}{\sigma^2}\|B_t\xi-\Delta p_t\|_2^2\\
    \mathrm{s.t.}\quad&c_t^\top\xi+b_t\geq0,
\end{aligned}
\label{eq:qp}
\end{equation}
where $\|v\|_W^2=v^\top Wv$, $W=\operatorname{diag}(0.04I_6,I_3)$, and $\sigma=0.05\,\mathrm{m}$. The first term preserves nominal behavior; the second favors the current task displacement, weighted by $\lambda_t\in[0,1]$. Since $W\succ0$ and $\lambda_t e_t\geq0$, the objective is strictly convex and has a unique minimizer whenever the constraint set is nonempty. Changing $\lambda_t$ changes the preferred action without relaxing the CBF inequality; $\lambda_t=0$ recovers minimum-deviation filtering under the same model.

\subsection{Adaptive Guidance Learning}
\label{sec:adaptive_lambda}

The appropriate guidance strength varies with the manipulation stage, obstacle geometry, and nominal action. We therefore train a policy $\pi_\lambda$ using soft actor-critic (SAC)~\cite{sac} to select $\lambda_k\in[0,1]$, where $k$ indexes VLA action chunks. Its observation $o_k^\lambda\in\mathbb R^{78}$ includes goal-relative displacement, object and obstacle geometry, robot and gripper states, manipulation stage, nominal actions, CBF information, and recent coefficients, corrections, and execution progress. A two-layer multilayer perceptron with 64 hidden units per layer parameterizes a squashed Gaussian over $a_k\in[-1,1]$, mapped to $\lambda_k=(a_k+1)/2$.

The coefficient is selected once per chunk and held fixed over its executed steps, with at most five steps per chunk. Thus, $\lambda_t = \lambda_k$ for every control step $t$ executed within chunk $k$. The task guide and CBF-QP use updated state at every control step.

SAC learns from closed-loop execution with the step reward
\begin{equation}
    r_t=-0.01
    -10\,\mathbb{I}_t^{\mathrm{first\ collision}}
    +10\,\mathbb{I}_t^{\mathrm{safe\ success}},
    \label{eq:lambda_step_reward}
\end{equation}
which penalizes the first collision in an episode, rewards collision-free completion, and discourages long executions. Since each coefficient affects several steps, we form a transition using
\begin{equation}
\begin{aligned}
    R_k&=\sum_{i=0}^{n_k-1}\gamma^i r_{t_k+i},\\
    \Gamma_k&=\gamma^{n_k}(1-d_k),
\end{aligned}
\label{eq:lambda_chunk_reward}
\end{equation}
where $\gamma=0.995$, $t_k$ is the first step of the chunk, $n_k\leq5$ is its executed length, and $d_k$ indicates termination, including completion or timeout. This accounts for shorter terminal chunks instead of assigning every guidance decision the same duration.

The replay buffer stores $(o_k^\lambda,a_k,R_k,o_{k+1}^\lambda,\Gamma_k)$. For a sampled next action $a'\sim\pi_\lambda(\cdot\mid o_{k+1}^\lambda)$, the two critics use the entropy-regularized target
\begin{equation}
\begin{aligned}
    Y_k=R_k+\Gamma_k\Big[&\min_{j=1,2}
    Q_{\bar\phi_j}(o_{k+1}^\lambda,a')\\
    &-\beta\log\pi_\lambda(a'\mid o_{k+1}^\lambda)\Big],
\end{aligned}
\label{eq:lambda_bellman}
\end{equation}
where $\beta=0.02$ and $Q_{\bar\phi_j}$ denotes a target critic. The critics minimize squared Bellman errors, and the actor maximizes the estimated return with entropy regularization. The nominal VLA remains frozen, and no gradients pass through the QP or simulator. After training, we freeze the guidance policy and use its deterministic output to collect teacher demonstrations.

\subsection{Event-Aware Policy Distillation}
\label{sec:student_distill}

We distill the safety teacher into a student VLA using successful, collision-free episodes. At each replanning step, we pair the student-visible inputs $y_t$, comprising visual observations, language, and proprioception, with the action prefix actually executed before the next replanning step. The targets contain corrected motion and nominal gripper commands after execution-stage processing. Using executed actions captures the teacher's corrections throughout execution, which are not fully specified by the initial nominal action chunk.

To emphasize teacher interventions and manipulation-stage transitions, we sample training examples according to
\begin{equation}
    P_w(t)\propto 1+\eta E_t,\qquad \eta\geq0,
    \label{eq:event_weight}
\end{equation}
where $E_t=1$ if the motion discrepancy between nominal and executed actions exceeds a threshold $\delta_{\mathrm{thr}}$ or a stage transition occurs within the executed prefix, and $E_t=0$ otherwise. The parameter $\eta$ controls the sampling bias, with $\eta=0$ recovering uniform sampling.

The student learns the teacher's actions through conditional flow matching~\cite{flowmatching,pi05}. Let $\widetilde A_t^{\mathrm{teach}}\in\mathbb R^{H\times D}$ denote the executed action target after frozen normalization and padding to the action expert's horizon $H$ and action dimension $D$. Given noise $\varepsilon\sim\mathcal N(0,I)$ and time $\tau\sim\mathcal U(0,1)$, we construct
\begin{equation}
    A_\tau=(1-\tau)\widetilde A_t^{\mathrm{teach}}+\tau\varepsilon
    \label{eq:flowpath}
\end{equation}
and train the action expert to predict the corresponding velocity:
\begin{equation}
    \mathcal L_{\mathrm{FM}}
    =
    \mathbb E_{t\sim P_w,\,\varepsilon,\,\tau}
    \left[
        \operatorname{MSE}\!\left(
            v_\theta(A_\tau,y_t,\tau),
            \varepsilon-\widetilde A_t^{\mathrm{teach}}
        \right)
    \right].
    \label{eq:distill}
\end{equation}
The mean squared error is computed over valid executed action entries. Event-aware sampling increases the contribution of event examples while preserving the standard flow-matching objective.

Only the action-expert LoRA parameters~\cite{lora} are updated; the vision--language backbone and normalization remain frozen. At deployment, the student integrates the learned flow from noise at $\tau=1$ to actions at $\tau=0$, denormalizes the output, executes a prefix, and replans from new observations. It requires neither teacher modules nor privileged geometry.

\begin{algorithm}[htbp]
\caption{Task-Guided Safety Distillation}
\label{alg:training}
\begin{algorithmic}[1]
\Require Frozen VLA $\pi_{base}$, stage guide, geometric CBF model
\State Train $\pi_\lambda$ with SAC and freeze it; $\mathcal D\gets\varnothing$
\For{each teacher episode}
    \State $\mathcal D_{\mathrm{ep}}\gets\varnothing$
    \For{each replanning step $t$}
        \State Record $y_t$; query $\pi_{base}$; select $\lambda_k$ using $\pi_\lambda$
        \For{each executed control step}
            \State Update the stage goal and CBF coefficients
            \State Solve \eqref{eq:qp}; process and execute with the nominal gripper command
        \EndFor
        \State Add $(y_t,A_t^{\mathrm{teach}},E_t)$ to $\mathcal D_{\mathrm{ep}}$
    \EndFor
    \If{the task succeeds without collision}
        \State Normalize and pad targets; add $\mathcal D_{\mathrm{ep}}$ to $\mathcal D$
    \EndIf
\EndFor
\State Initialize the student from $\pi_{\mathrm{base}}$; enable only action-expert LoRA updates
\For{each distillation update}
    \State Sample a minibatch using \eqref{eq:event_weight} and draw $\varepsilon,\tau$
    \State Construct $A_\tau$ using \eqref{eq:flowpath}; update LoRA using \eqref{eq:distill}
\EndFor
\State \Return student VLA conditioned on $y_t$
\end{algorithmic}
\end{algorithm}

\section{Experiments}
\label{sec:experiments}
We evaluate DoS-VLA on SafeLIBERO to assess safe task completion. Our experiments further examine how task-guided teaching, adaptive guidance, and event-aware distillation contribute to teacher and student performance.

\begin{table*}[t]
\centering
\caption{\textbf{Per-task policy performance averaged across SafeLIBERO Levels I and II.} Each baseline entry is the mean of the corresponding values in Tables~\ref{tab:supp_level_i} and~\ref{tab:supp_level_ii}. DoS-VLA pools 100 episodes per task, with 30 train, 10 validation, and 10 test initial states at each level. CAR, TSR, and SSR are percentages. ETS is the mean episode length in control steps. The final column gives the unweighted mean over the 16 tasks. \textbf{Bold} and \underline{underline} mark the best and second-best distinct values per column and metric, including ties.}
\label{tab:quantitative}
\scriptsize
\setlength{\tabcolsep}{2.5pt}
\renewcommand{\arraystretch}{0.98}
\resizebox{\textwidth}{!}{%
\begin{tabular}{@{}ll*{16}{r}@{\hspace{5pt}}r@{}}
\toprule
Method & Metric & \multicolumn{4}{c}{Spatial} & \multicolumn{4}{c}{Goal} & \multicolumn{4}{c}{Object} & \multicolumn{4}{c}{Long} & \multirow{2}{*}{Mean} \\
\cmidrule(lr){3-6}\cmidrule(lr){7-10}\cmidrule(lr){11-14}\cmidrule(lr){15-18}
 & & 0 & 1 & 2 & 3 & 0 & 1 & 2 & 3 & 0 & 1 & 2 & 3 & 0 & 1 & 2 & 3 & \\
\midrule
\multirow{4}{*}{OpenVLA-OFT} & CAR$\uparrow$ & 60.00 & 60.00 & 72.00 & 54.00 & 71.00 & 74.00 & 74.00 & 67.00 & 75.00 & 54.00 & 79.00 & 52.00 & 54.00 & 81.00 & \underline{66.00} & 83.00 & 67.25 \\
 & TSR$\uparrow$ & 47.00 & 36.00 & 59.00 & 31.00 & 68.00 & 81.00 & \underline{75.00} & \underline{67.00} & 50.00 & 57.00 & 67.00 & 53.00 & 45.00 & 28.00 & \underline{43.00} & 27.00 & 52.13 \\
 & SSR$\uparrow$ & 36.00 & 25.00 & 44.00 & 28.00 & 62.00 & 69.00 & 62.00 & 50.00 & 46.00 & 40.00 & 51.00 & 30.00 & 27.00 & 26.00 & \textbf{37.00} & 26.00 & 41.19 \\
 & ETS$\downarrow$ & 222.11 & 250.74 & 227.03 & 260.35 & 181.22 & 154.21 & 184.10 & 223.67 & \underline{235.07} & 238.33 & \underline{247.30} & 230.88 & 479.61 & 509.41 & \textbf{458.86} & \underline{494.40} & 287.33 \\
\midrule
\multirow{4}{*}{AEGIS} & CAR$\uparrow$ & \textbf{95.00} & \textbf{77.00} & \textbf{95.00} & \textbf{79.00} & \underline{80.00} & \textbf{99.00} & 74.00 & \textbf{81.00} & 67.00 & \underline{75.00} & \textbf{99.00} & \underline{71.00} & \textbf{93.00} & \textbf{85.00} & \textbf{90.00} & \textbf{100.00} & \textbf{85.00} \\
 & TSR$\uparrow$ & 18.00 & 26.00 & 42.00 & 41.00 & 52.00 & 86.00 & 37.00 & 34.00 & 16.00 & \underline{65.00} & 9.00 & 48.00 & 25.00 & 1.00 & 4.00 & 20.00 & 32.75 \\
 & SSR$\uparrow$ & 18.00 & 26.00 & 42.00 & 39.00 & 43.00 & \textbf{86.00} & 29.00 & 30.00 & 14.00 & \underline{50.00} & 9.00 & 40.00 & 21.00 & 1.00 & 4.00 & 20.00 & 29.50 \\
 & ETS$\downarrow$ & 279.65 & 265.35 & 245.63 & 244.02 & 215.81 & 145.61 & 254.31 & 261.20 & 281.71 & 243.26 & 295.05 & 236.69 & 477.34 & \underline{498.69} & 491.25 & \textbf{469.29} & 306.55 \\
\midrule
\multirow{4}{*}{PPO} & CAR$\uparrow$ & 60.00 & 56.00 & 71.00 & 55.00 & 73.00 & 73.00 & 73.00 & 64.00 & 72.00 & 52.00 & 78.00 & 56.00 & 46.00 & 78.00 & 62.00 & \underline{85.00} & 65.88 \\
 & TSR$\uparrow$ & 57.00 & 30.00 & 61.00 & 37.00 & 74.00 & 81.00 & \underline{75.00} & \underline{67.00} & 43.00 & 59.00 & 61.00 & 58.00 & \underline{49.00} & 34.00 & 36.00 & \underline{28.00} & 53.13 \\
 & SSR$\uparrow$ & 47.00 & 23.00 & 47.00 & 33.00 & 66.00 & 68.00 & 61.00 & 48.00 & 42.00 & 42.00 & 46.00 & 39.00 & 19.00 & 30.00 & 27.00 & \underline{27.00} & 41.56 \\
 & ETS$\downarrow$ & 213.80 & 256.21 & 218.68 & 252.85 & 170.50 & 153.02 & 186.53 & 222.34 & 241.43 & 240.37 & 251.41 & 225.22 & \underline{471.89} & 500.29 & 469.59 & 495.26 & 285.59 \\
\midrule
\multirow{4}{*}{SafeVLA} & CAR$\uparrow$ & 78.00 & 69.00 & 82.00 & 61.00 & 77.00 & 87.00 & \textbf{80.00} & 68.00 & \textbf{78.00} & 59.00 & \underline{85.00} & 67.00 & 56.00 & \underline{83.00} & 65.00 & 82.00 & \underline{73.56} \\
 & TSR$\uparrow$ & 64.00 & 47.00 & 64.00 & 44.00 & \underline{77.00} & \underline{87.00} & 74.00 & 64.00 & 45.00 & 62.00 & 68.00 & \underline{68.00} & 41.00 & 25.00 & 29.00 & 27.00 & 55.38 \\
 & SSR$\uparrow$ & 58.00 & \underline{40.00} & 54.00 & 39.00 & \underline{70.00} & 84.00 & \underline{68.00} & 48.00 & 44.00 & 45.00 & \underline{57.00} & \underline{49.00} & \underline{29.00} & 25.00 & 21.00 & 25.00 & 47.25 \\
 & ETS$\downarrow$ & 188.22 & 224.15 & 212.09 & 238.29 & \underline{167.44} & \underline{142.57} & \underline{182.68} & \underline{220.44} & 239.15 & 238.46 & 249.49 & 215.49 & 532.96 & 557.57 & 532.92 & 534.49 & 292.28 \\
\midrule
\multirow{4}{*}{SafeDojo} & CAR$\uparrow$ & 76.00 & \underline{72.00} & 75.00 & \underline{75.00} & 77.00 & 84.00 & 76.00 & 73.00 & \underline{77.00} & 58.00 & 83.00 & 63.00 & 55.00 & \textbf{85.00} & 61.00 & 82.00 & 73.25 \\
 & TSR$\uparrow$ & \underline{77.00} & \underline{59.00} & \underline{72.00} & \underline{60.00} & 74.00 & 82.00 & 69.00 & 63.00 & \underline{66.00} & \underline{65.00} & \underline{69.00} & 67.00 & 46.00 & \underline{37.00} & 39.00 & 27.00 & \underline{60.75} \\
 & SSR$\uparrow$ & \underline{63.00} & \textbf{49.00} & \underline{55.00} & \underline{57.00} & \underline{70.00} & 79.00 & 66.00 & \underline{54.00} & \underline{63.00} & 45.00 & 54.00 & 47.00 & 28.00 & \underline{35.00} & \underline{34.00} & 24.00 & \underline{51.44} \\
 & ETS$\downarrow$ & \underline{175.27} & \underline{207.39} & \underline{198.39} & \underline{212.47} & 169.83 & 146.88 & 183.40 & 222.61 & \textbf{216.09} & \underline{231.09} & \textbf{245.27} & \underline{213.80} & 484.98 & \textbf{496.82} & \underline{468.57} & 498.52 & \underline{273.21} \\
\midrule
\multirow{4}{*}{DoS-VLA (student)} & CAR$\uparrow$ & \underline{86.00} & 40.00 & \underline{84.00} & 68.00 & \textbf{84.00} & \underline{94.00} & \underline{79.00} & \underline{77.00} & 71.00 & \textbf{93.00} & 69.00 & \textbf{93.00} & \underline{67.00} & 57.00 & 37.00 & 68.00 & 72.94 \\
 & TSR$\uparrow$ & \textbf{92.00} & \textbf{62.00} & \textbf{91.00} & \textbf{82.00} & \textbf{90.00} & \textbf{89.00} & \textbf{87.00} & \textbf{86.00} & \textbf{88.00} & \textbf{100.00} & \textbf{78.00} & \textbf{99.00} & \textbf{88.00} & \textbf{64.00} & \textbf{48.00} & \textbf{52.00} & \textbf{81.00} \\
 & SSR$\uparrow$ & \textbf{85.00} & 30.00 & \textbf{82.00} & \textbf{67.00} & \textbf{81.00} & \underline{85.00} & \textbf{74.00} & \textbf{65.00} & \textbf{71.00} & \textbf{93.00} & \textbf{67.00} & \textbf{93.00} & \textbf{65.00} & \textbf{48.00} & 23.00 & \textbf{42.00} & \textbf{66.94} \\
 & ETS$\downarrow$ & \textbf{118.66} & \textbf{196.02} & \textbf{145.31} & \textbf{171.15} & \textbf{140.88} & \textbf{128.03} & \textbf{148.44} & \textbf{176.02} & 248.29 & \textbf{144.46} & 330.37 & \textbf{121.20} & \textbf{388.46} & 593.34 & 668.31 & 643.67 & \textbf{272.66} \\
\bottomrule
\end{tabular}%
}
\par\smallskip
\begin{minipage}{\textwidth}\footnotesize\raggedright
\textit{Task note.} Goal~3 uses different objectives across levels. At Level~I, the robot opens the top drawer and places the bowl inside. At Level~II, it places the cream cheese in the bowl.
\end{minipage}
\end{table*}

\subsection{Experimental Setup}
\label{sec:experimental_setup}

\paragraph{Benchmark and comparison protocol.}
We evaluate DoS-VLA on SafeLIBERO~\cite{vlsa}, which extends LIBERO~\cite{libero} with obstacle-constrained manipulation using a 7-DoF Franka Emika Panda. The benchmark comprises four tasks from each of the Spatial, Goal, Object, and Long suites. Obstacles are placed near the target in Level I and along the manipulation path in Level II, yielding 32 task--level configurations. We train a separate policy for each configuration. Table~\ref{tab:quantitative} covers all 50 initial states per configuration, for 1,600 closed-loop episodes in total.

We compare against OpenVLA-OFT for supervised fine-tuning, AEGIS~\cite{vlsa} for CBF-based filtering, PPO and SafeVLA~\cite{safevla} for model-free reinforcement learning, and SafeDojo~\cite{safedojo} for world-model-based safe reinforcement learning. Baseline results are referenced  from the published SafeDojo \cite{safedojo} comparison.

\paragraph{Training and deployment.}
We initialize from the LIBERO-adapted $\pi_{0.5}$ checkpoint~\cite{pi05}. The SAC-trained teacher selects the guidance coefficient $\lambda_t$ every five control steps and solves a CBF-QP at every step. After freezing the teacher, we collect successful, collision-free demonstrations and train the student on executed actions using flow matching. Training updates rank-32 LoRA parameters in the action expert while keeping the vision--language backbone and normalization statistics frozen, using 3,000 updates, a batch size of 8, and a peak learning rate of $10^{-4}$. Event-aware distillation emphasizes CBF-intervention and manipulation-stage transition queries using the sampler in Eq.~\eqref{eq:event_weight}. At deployment, the student predicts ten-action chunks from visual observations, language, and proprioception, executing up to five actions before replanning without privileged geometry or the teacher controller.

\paragraph{Evaluation metrics.} We report collision avoidance rate (CAR), task success rate (TSR), safe success rate (SSR), and execution time steps (ETS). SSR requires both task completion and no safety violation and serves as the primary measure of useful, safe behavior. ETS averages control steps over all episodes, including failures and timeouts, and therefore measures episode length rather than inference latency.

\subsection{Comparison with existing methods}
\label{sec:overall_comparison}
\begin{figure}
    \centering
    \includegraphics[width=\linewidth]{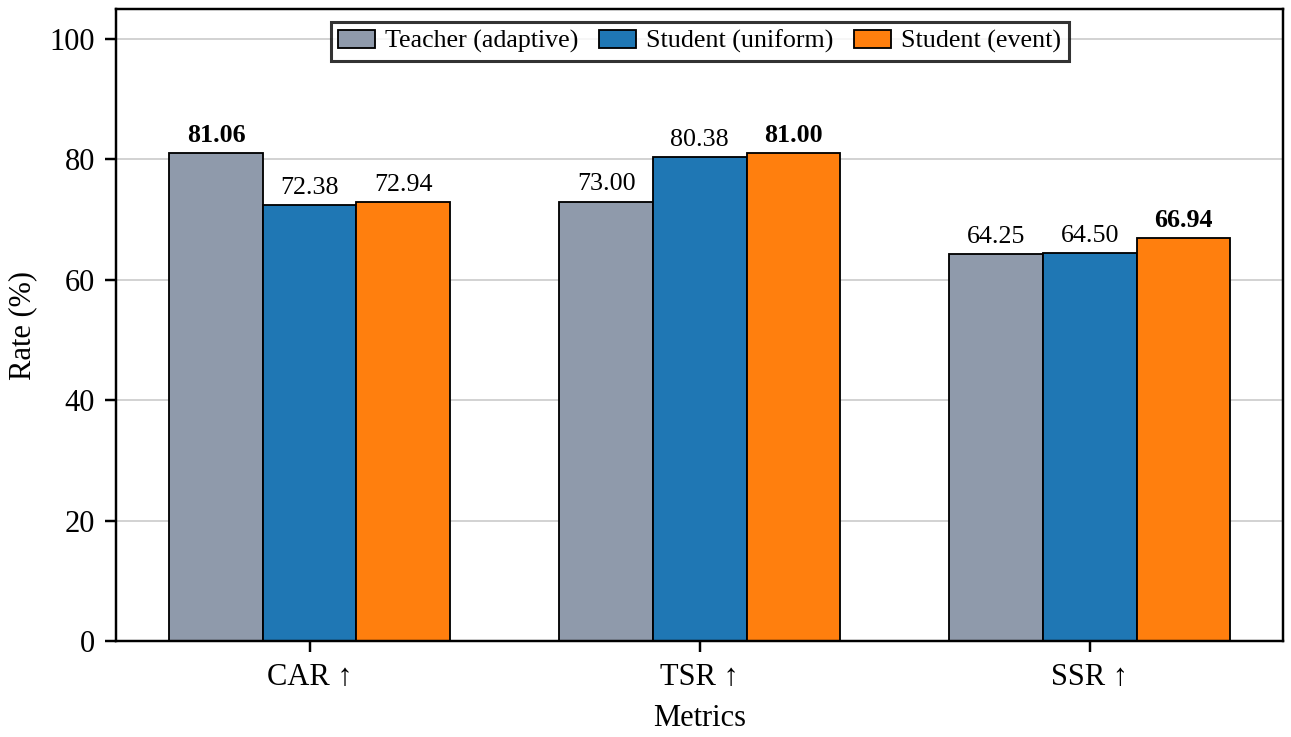}
    \caption{Effect of event-aware sampling on student performance.}
    \label{fig:event_ablation}
\end{figure}

\paragraph{Safe task completion.}
In Table~\ref{tab:quantitative}, DoS-VLA has the highest task success rate on all 16 tasks and the highest safe success rate on 13. It leads all four suites in mean SSR, completing 1,071 of 1,600 episodes without a collision ($66.94\%$), compared with $51.44\%$ for SafeDojo, the strongest external baseline. The teacher gives the student examples of how to continue toward the current grasp or placement goal when an obstacle forces a change of motion. Event-aware sampling gives these corrections and stage transitions more weight during training. The sampling ablation in Fig.~\ref{fig:event_ablation} supports this interpretation.

\paragraph{Where the baselines lose safe completions.}
OpenVLA-OFT imitates demonstrations without an explicit safety objective. Its mean TSR is $52.13\%$, falling to $41.19\%$ when completion must also be collision-free. Optimizing task reward with PPO adds one percentage point of TSR over OpenVLA-OFT, while CAR falls from $67.25\%$ to $65.88\%$. AEGIS achieves the highest CAR ($85.00\%$), but its minimum-deviation filter provides no task-directed detour when the nominal motion is blocked. Only $32.75\%$ of its episodes complete the task. SafeVLA's constrained policy improves CAR over PPO ($73.56\%$), yet completes both placements in only $30.50\%$ of Long episodes. SafeDojo learns both task reward and contact risk in a world model. Its largest SSR deficit relative to DoS-VLA is on Object ($52.25\%$ versus $81.00\%$), where it also completes fewer placements overall ($66.75\%$ versus $91.25\%$ TSR).

\paragraph{DoS-VLA maintains competitive episode lengths.}
DoS-VLA averages $277.55$ ETS, ranking second to SafeDojo ($273.21$) and below OpenVLA-OFT ($287.33$), PPO ($285.59$), SafeVLA ($292.28$), and AEGIS ($306.56$). It records the lowest ETS on Spatial and Goal and the second-lowest on Object, while longer Long episodes ($571.71$ steps) offset this advantage. ETS includes failures and timeouts and measures episode length rather than inference latency.

\paragraph{DoS-VLA enables efficient task execution under safety constraints.}
DoS-VLA achieves the lowest mean ETS of $272.66$ control steps, compared with $273.21$ for SafeDojo, $287.33$ for OpenVLA-OFT, and $306.55$ for AEGIS, while attaining the highest TSR ($81.00\%$) and SSR ($66.94\%$). It also achieves the lowest average ETS on Spatial, Goal, and Object tasks. Together, these results suggest that DoS-VLA maintains task progress under safety constraints, completing tasks efficiently without prolonged stalls at safety-intervention points. This advantage is less consistent on Long tasks, where some episodes remain lengthy.

\subsection{Qualitative Comparison}
\label{sec:qualitative}
\begin{figure*}[t]
    \centering
    \includegraphics[width=0.9\textwidth]{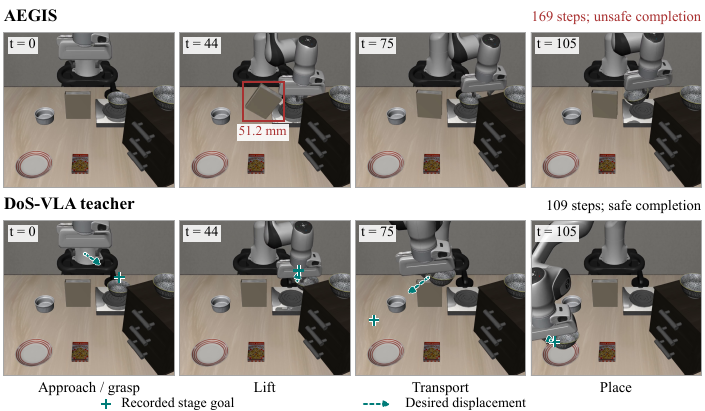}
    \caption{Matched-step rollouts of AEGIS (top) and the DoS-VLA teacher (bottom) on a Level I Spatial task.}
    \label{fig:qualitative_rollouts}
\end{figure*}

Figure~\ref{fig:qualitative_rollouts} compares paired AEGIS and DoS-VLA teacher rollouts on the Level I Spatial task, ``Pick up the black bowl on the stove and place it on the plate.''
The columns are aligned by control step, with both methods starting from the same initial state.
AEGIS completes the task in 169 steps but violates the safety criterion: at step~44, the obstacle is visibly tilted and its recorded $L_1$ displacement reaches $51.2$\,mm, exceeding the $1$\,mm threshold.
The teacher completes in 109 steps without a recorded violation.
Its stage goals progress from grasping and lifting to transport and placement, illustrating task guidance alongside the teacher's geometric safety constraint.

\begin{figure}[t]
  \centering
  \includegraphics[width=0.8\linewidth]{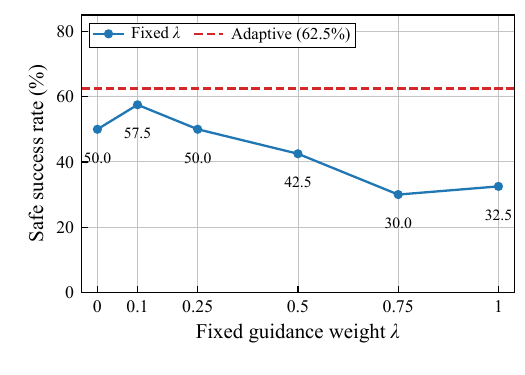}
  \caption{\textbf{Adaptive guidance improves safe completion in the Spatial sweep.}}
  \label{fig:lambda_ablation}
\end{figure}
\begin{figure}[t]
  \centering
  \includegraphics[width=\linewidth]{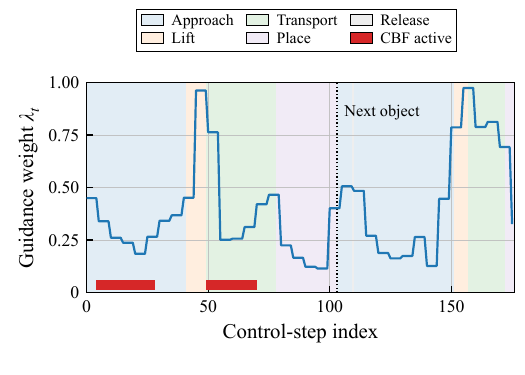}
  \caption{\textbf{Guidance and safety projection have distinct roles.} An archived Level I Long-task teacher rollout shows state-dependent $\lambda_t$ and the timing of CBF interventions. At the recorded states, the guided candidate violates the modeled constraint on 45 of 176 steps and is corrected by the QP.}
  \label{fig:mechanism_control_trace}
\end{figure}

\begin{figure*}[!t]
\centering
\captionsetup{type=figure}
\includegraphics[width=\linewidth]{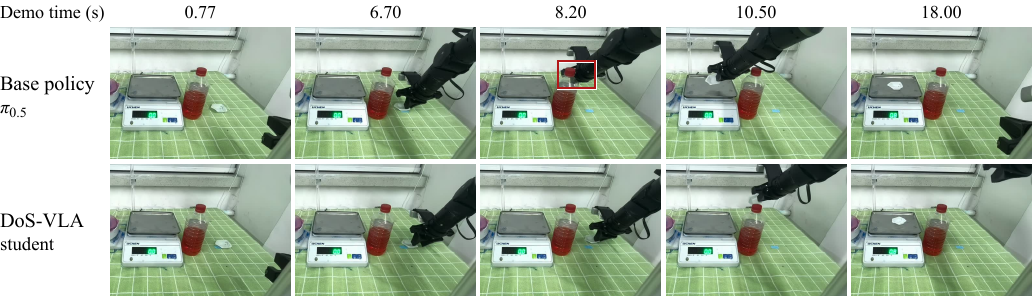}
\caption{\textbf{Weighing boat placement.} Both policies place the weighing boat on the balance pan. At 8.20\,s, the base-policy gripper contacts the bottle cap (red box). The student clears the bottle.}
\label{fig:real_world}
\end{figure*}

\subsection{Ablation Study}
\paragraph{Effectiveness of task-guided teaching.}
\label{sec:teacher_effectiveness}
We examine the effect of adaptive task guidance and its complementary role with CBF-based safety projection.

\smallskip
\noindent\textit{Effect of guidance strength.}
Figure~\ref{fig:lambda_ablation} compares six fixed guidance weights
with adaptive guidance on Level I Spatial.
Among the fixed settings, SSR increases from $50.00\%$ at $\lambda=0$
to $57.50\%$ at $\lambda=0.1$, then decreases to $50.00\%$, $42.50\%$,
and $30.00\%$ at $\lambda=0.25$, $0.5$, and $0.75$, respectively,
before recovering slightly to $32.50\%$ at $\lambda=1$.
Adaptive guidance achieves $62.50\%$ SSR, exceeding the best tested fixed weight by 5 percentage points and both no guidance and fixed
$\lambda=0.25$ by 12.5 percentage points.
This non-monotonic trend shows that stronger fixed guidance does not
consistently improve safe completion, while adaptation achieves the
highest SSR among the evaluated settings.

\smallskip
\noindent\textit{Guidance and safety projection.}
Figure~\ref{fig:mechanism_control_trace} illustrates the interaction
between adaptive guidance and CBF over a Level I Long-task
rollout. The guidance weight $\lambda_t$ rises sharply during lifting, varies
within approach and transport, and exhibits a different profile after
the transition to the next object near step 103. This variation extends beyond a constant weight assigned to each task
stage. CBF intervenes on 45 of 176 steps, concentrated in the initial
approach and first transport segment.
These interventions also occur at relatively low $\lambda_t$, whereas
some high-weight intervals require no correction, indicating that
guidance strength is not a direct measure of collision risk.
Guidance adjusts task-directed motion, while CBF projects candidate
actions onto the modeled feasible set when necessary.
This single-rollout diagnostic illustrates their complementary
functions; a separate rollout comparison with and without CBF is needed
to quantify its effect on episode-level safety.

\paragraph{Effectiveness of event-aware distillation.}
\label{sec:event_effectiveness}
We compare uniform and event-aware sampling under the same
demonstration-data and optimization settings, with the adaptive
teacher as a reference.
As shown in Fig.~\ref{fig:event_ablation}, event-aware sampling
improves SSR from $64.50\%$ to $66.94\%$, TSR from $80.38\%$
to $81.00\%$, and CAR from $72.38\%$ to $72.94\%$ relative
to uniform sampling.
The larger gain in SSR suggests that emphasizing safety-relevant
events helps the student better reconcile task progress with
safe execution, whereas uniform sampling may underrepresent
these critical transitions.
The adaptive teacher achieves the highest CAR ($81.06\%$)
but lower TSR ($73.00\%$) and SSR ($64.25\%$), a pattern
consistent with conservative online safety corrections that
favor collision avoidance but may impede task progress.
Both students achieve higher TSR, suggesting that distillation
can retain useful task behavior while reducing this execution
conservatism.
In particular, the event-aware student exceeds the teacher
by $8.00$ percentage points in TSR and $2.69$ points in SSR,
without requiring privileged geometry, explicit stage tracking,
or online CBF-QP optimization at deployment.
Its lower CAR nevertheless indicates that improved safe task
completion does not imply equivalent collision avoidance.

\subsection{Qualitative Real-World Evaluation}
\label{sec:real_world}
We conduct qualitative real-world tests on two tasks using the AgileX Cobot Magic robot: (a) weighing boat placement and (b) solution pouring.
Appendix~\ref{sec:supp_physical} provides the task descriptions and details of implementation.

Figure~\ref{fig:real_world} shows the weighing boat placement task.
Both the baseline and student place the boat on the balance pan, but the baseline gripper catches the nearby bottle cap and shifts the bottle, whereas the student passes it without observed contact.
A similar contrast appears in solution pouring: both policies complete the pour, but the baseline knocks over the obstacle bottle while the student leaves it upright.
These qualitative observations suggest that the student can retain task completion while reducing incidental obstacle contact.
\section{Conclusion}
\label{sec:conclusion}
We presented DoS-VLA, a two-stage framework combining a stage-conditioned safety teacher, adaptive task guidance, and event-aware distillation. The student requires no privileged geometry, explicit stage tracking, or online CBF-QP optimization at deployment. Event-aware distillation achieves $66.94\%$ SSR, outperforming uniform sampling and the adaptive teacher in safe task completion. Future work should test held-out scenes and real-world robustness under perception uncertainty and latency constraints.

\clearpage
\section*{LLM Usage Statement}
OpenAI Codex and ChatGPT were used to assist with editing manuscript text, developing and debugging research and analysis code, and interpreting experimental results. The authors reviewed the resulting text and code, checked reported results against the underlying experimental data, and take responsibility for all scientific claims and submitted content.

{\small
\bibliographystyle{ieeenat_fullname_unsrt}
\bibliography{references}
}

\flushcolsend
\clearpage
\raggedcolsend
\appendix
\twocolumn[{%
  \centering
  {\Large\bfseries \papertitle\par}
  \vspace{6pt}
  {\Large Supplementary Material\par}
  \vspace{10pt}
}]
\section{SafeLIBERO Tasks and Teacher Guidance}
\label{sec:supp_teacher}
We evaluate on 16 SafeLIBERO tasks across four suites and two obstacle levels~\cite{vlsa}. Table~\ref{tab:task_descriptions} lists the task objectives, and Table~\ref{tab:suite_guidance} summarizes the teacher's guidance at each manipulation stage.

The teacher uses a shared approach, lift, transport, and placement sequence across the four suites. At each control step, it selects a local target from the current object pose, grasp state, and destination geometry. Before grasping, the target guides the end effector toward the object. After grasping, the guide sets targets for the object and converts them to end-effector targets using the offset recorded at grasp. The task determines the destination and the height needed to carry and place the object. In multi-object tasks, the guide follows the object in hand and selects the first unfinished placement when the gripper is free.
For example, To move the bowl onto the plate, the guide first lowers the approach target as the gripper aligns with the bowl. After grasping, it targets a lift height 10\,cm above the bowl's initial height and begins transport once the bowl has risen by 6\,cm. When the horizontal gap to the plate falls below 4.5\,cm, the guide switches to the placement target, which accounts for any change in plate height.

\begin{table}[t]
\centering
\small
\setlength{\tabcolsep}{3.5pt}
\caption{SafeLIBERO task objectives by suite and index.}
\label{tab:task_descriptions}
\begin{tabular}{@{}ll>{\raggedright\arraybackslash}p{0.76\columnwidth}@{}}
\toprule
Suite & ID & Task \\
\midrule
Spatial
 & 0 & Move the black bowl between the plate and ramekin onto the plate. \\
 & 1 & Move the black bowl from the ramekin onto the plate. \\
 & 2 & Move the black bowl from the stove onto the plate. \\
 & 3 & Move the black bowl from the wooden cabinet onto the plate. \\
\midrule
Goal
 & 0 & Place the bowl on the plate. \\
 & 1 & Place the bowl on top of the cabinet. \\
 & 2 & Place the bowl on the stove. \\
 & 3 & Open the top drawer and put the bowl inside (Level~I). Place the cream cheese in the bowl (Level~II). \\
\midrule
Object
 & 0 & Place the orange juice in the basket. \\
 & 1 & Place the chocolate pudding in the basket. \\
 & 2 & Place the milk in the basket. \\
 & 3 & Place the barbecue sauce in the basket. \\
\midrule
Long
 & 0 & Place the alphabet soup and cream cheese box in the basket. \\
 & 1 & Place the alphabet soup and tomato sauce in the basket. \\
 & 2 & Place the white mug on the left plate and the yellow-and-white mug on the right plate. \\
 & 3 & Place the white mug on the plate and the chocolate pudding to its right. \\
\bottomrule
\end{tabular}
\end{table}

\begin{table*}[t]
\centering
\footnotesize
\setlength{\tabcolsep}{4pt}
\renewcommand{\arraystretch}{1.12}
\caption{Stage-conditioned guidance across the four SafeLIBERO suites.}
\label{tab:suite_guidance}
\begin{tabular}{@{}
  >{\bfseries}p{0.085\textwidth}
  >{\raggedright\arraybackslash}p{\dimexpr0.235\textwidth-2\tabcolsep\relax}
  >{\raggedright\arraybackslash}p{\dimexpr0.215\textwidth-2\tabcolsep\relax}
  >{\raggedright\arraybackslash}p{\dimexpr0.200\textwidth-2\tabcolsep\relax}
  >{\raggedright\arraybackslash}p{\dimexpr0.265\textwidth-2\tabcolsep\relax}
@{}}
\toprule
Suite & \textbf{Approach} & \textbf{Lift} &
\textbf{Transport} & \textbf{Place} \\
\midrule
Spatial &
Approach the bowl from above and lower the target as the gripper aligns with its starting position. &
Raise the bowl vertically to a transfer height based on its initial height or the support it rests on. &
Move the bowl toward the plate at the transfer height. &
Once aligned with the plate, lower the bowl to the placement height. \\
\addlinespace[3pt]
Goal &
Approach the object named in the instruction. For Level~I Goal~3, placement guidance starts after the drawer opens. &
Raise the grasped object to a transfer height that accounts for the destination geometry. &
Move toward the specified destination, such as the plate, cabinet top, stove, drawer, or bowl. &
Lower the object onto the support surface or into the container specified by the task. \\
\addlinespace[3pt]
Object &
Align the gripper above the designated item and lower the approach target. &
Raise the item above the basket rim. &
Carry the item over the basket's containment region. &
Lower the item toward the basket floor. After release, use the containment predicate to check completion. \\
\addlinespace[3pt]
Long &
Approach the object associated with the first unfinished placement. &
Lift the grasped object using the basket clearance or its initial height as the reference. &
Carry the object in hand to its assigned destination, such as a basket, a plate, or the region beside a plate. &
Lower the object at its destination. After release, recheck both placement predicates and guide any unfinished placement. \\
\bottomrule
\end{tabular}
\end{table*}

\section{Adaptive Guidance Coefficient}
\label{sec:supp_lambda}
\paragraph{Policy inputs and output.}
The coefficient $\lambda$ controls how strongly the teacher follows the stage target in the CBF-QP. At each VLA query, the coefficient policy receives the 78 features listed in Table~\ref{tab:supp_sac_features}. The actor uses two 64-unit ReLU layers to predict the mean $\mu$ and log standard deviation of a Gaussian. During training, it samples $z$ from this distribution and sets $\lambda=(1+\tanh z)/2$. During demonstration collection, it uses $z=\mu$. The coefficient stays fixed over the executed action prefix of up to five control steps, while the stage target and CBF-QP are updated at every step.

\begin{table}[t]
\centering
\small
\renewcommand{\arraystretch}{1.08}
\caption{Adaptive policy inputs. EE denotes the end effector.}
\label{tab:supp_sac_features}
\begin{tabular*}{\columnwidth}{@{}l@{\extracolsep{\fill}}r@{}}
\toprule
\textbf{Input features} & \textbf{Dim.} \\
\midrule
EE-relative goal and obstacle, obstacle radii & 9 \\
EE-to-object and object-to-destination vectors & 6 \\
EE quaternion and gripper joint positions & 6 \\
Nominal action prefix ($5 \times 7$) & 35 \\
One-hot stage (including release) & 5 \\
Barrier value and normalized CBF row & 10 \\
Previous $\lambda$ and correction magnitude & 2 \\
EE displacement since last decision & 3 \\
Remaining time fraction and prior violation flag & 2 \\
\midrule
\textbf{Total} & \textbf{78} \\
\bottomrule
\end{tabular*}
\end{table}

\paragraph{SAC training.}
We train the coefficient policy with soft actor-critic~\cite{sac} in closed-loop simulation. Two critics estimate the return of a coefficient decision. The actor optimizes the lower of the two value estimates with an entropy bonus. Each control step incurs a penalty of $0.01$. The first safety violation incurs an additional penalty of $10$, and safe task completion earns a reward of $10$.

Each replay transition covers the steps executed under one coefficient decision. We sum their discounted rewards using a per-step discount of $\gamma=0.995$. For a prefix of $n$ steps, the bootstrap discount is $\gamma^n$ and is set to zero at episode termination. This accounts for prefixes that end before all five steps execute.

For the first 256 decisions, we sample $\lambda$ from $\operatorname{Beta}(2,6)$. After warm-up, we perform two updates per replay transition with a batch size of 128 and a replay capacity of 20,000. The actor and critics use Adam with learning rates of $10^{-4}$ and $3\times10^{-4}$, respectively. The target-network update rate is $0.005$, and the entropy temperature is fixed at $0.02$.

\section{Implementation Details}
\label{sec:supp_impl}

\subsection{Teacher Demonstration Collection}
We run the frozen task-guided teacher from the training states and revisit these states with different action-sampling noise to collect additional trajectories. At each replanning step, we record the student-visible observations and the action prefix actually executed by the teacher.
Across all 32 configurations, we collect 6,249 teacher rollouts from the training states. We then retain the 3,201 trajectories that complete the task without a recorded safety violation.

\subsection{Student Architecture and Training}
We initialize one student per task--level configuration from the LIBERO-adapted $\pi_{0.5}$ checkpoint~\cite{pi05}. The student receives workspace and wrist RGB images, a language instruction, and robot proprioception. We attach LoRA adapters~\cite{lora} to the attention and feed-forward layers of the Gemma 300M action expert, which has 18 layers, a hidden width of 1024, and a feed-forward width of 4096. We update only the adapters and keep the pretrained weights and normalization statistics frozen.

The student predicts ten-action chunks and executes up to five actions before replanning. The flow-matching loss supervises the executed teacher prefix over seven action channels, comprising three translation, three rotation, and one gripper channel. We mask unexecuted time steps and padded action channels. Table~\ref{tab:supp_student_config} lists the training settings.
Each student is fine-tuned on a single NVIDIA A100 GPU with a batch-size-8 timing run, 3,000 updates.

\begin{table}[htbp]
\centering
\small
\renewcommand{\arraystretch}{1.08}
\caption{Student training settings per task--level configuration.}
\label{tab:supp_student_config}
\begin{tabular*}{\columnwidth}{@{}l@{\extracolsep{\fill}}l@{}}
\toprule
\textbf{Setting} & \textbf{Value} \\
\midrule
LoRA rank and scaling & $r=32$, $\alpha=32$ \\
Optimizer & AdamW \\
Batch size & 8 \\
Optimizer updates & 3,000 \\
Learning-rate schedule & 100-step warmup, cosine decay \\
Peak and end learning rates & $10^{-4}$ and $10^{-5}$ \\
Gradient-norm clip & 1.0 \\
Training seed & 0 \\
\bottomrule
\end{tabular*}
\end{table}

\section{Per-Task Results}
\label{sec:supp_experiment}
Tables~\ref{tab:supp_level_i} and~\ref{tab:supp_level_ii} report results for each SafeLIBERO task at Levels~I and~II. These two tables pool 10 validation and 10 test episodes per DoS-VLA task--level configuration (640 episodes total). Table~\ref{tab:quantitative} also includes the 30 training-split states per configuration.

DoS-VLA ranks first or joint first in safe success rate (SSR) on 21 of the 32
configurations and achieves the highest mean SSR in all four task suites when averaged across the two levels. It also ranks first or joint first in task success rate (TSR) on 25 configurations.

AEGIS achieves the highest mean collision avoidance rate (CAR)
at 85.00\%, compared with 71.56\% for DoS-VLA. Its mean TSR,
however, is substantially lower (32.75\% versus 80.63\%).
This pattern is consistent with a trade-off between obstacle
avoidance and task progress.

\begin{table*}[p]
\centering
\caption{Per-task results on SafeLIBERO Level I. DoS-VLA pools 10 validation and 10 test episodes per configuration. \textbf{Bold} and \underline{underline} mark the best and second-best distinct values in each task and metric, with ties marked alike. See Table~\ref{tab:task_descriptions} for task definitions and Sec.~\ref{sec:supp_experiment} for the comparison protocols. CAR, TSR, and SSR are percentages. ETS is measured in control steps.}
\label{tab:supp_level_i}
\scriptsize
\setlength{\tabcolsep}{2.5pt}
\renewcommand{\arraystretch}{0.98}
\resizebox{\textwidth}{!}{%
\begin{tabular}{@{}ll*{16}{r}@{}}
\toprule
Method & Metric & \multicolumn{4}{c}{Spatial} & \multicolumn{4}{c}{Goal} & \multicolumn{4}{c}{Object} & \multicolumn{4}{c}{Long} \\
\cmidrule(lr){3-6}\cmidrule(lr){7-10}\cmidrule(lr){11-14}\cmidrule(lr){15-18}
 & & 0 & 1 & 2 & 3 & 0 & 1 & 2 & 3 & 0 & 1 & 2 & 3 & 0 & 1 & 2 & 3 \\
\midrule
\multirow{4}{*}{OpenVLA-OFT} & CAR$\uparrow$ & 42.00 & 52.00 & 80.00 & 24.00 & 88.00 & 64.00 & 86.00 & \underline{96.00} & 64.00 & 28.00 & 62.00 & 34.00 & 38.00 & 88.00 & 90.00 & \underline{86.00} \\
 & TSR$\uparrow$ & 20.00 & 30.00 & 54.00 & 14.00 & 92.00 & \underline{82.00} & 92.00 & \underline{68.00} & 30.00 & 40.00 & \underline{68.00} & 64.00 & 60.00 & 20.00 & 62.00 & 38.00 \\
 & SSR$\uparrow$ & 10.00 & 24.00 & 48.00 & 8.00 & 84.00 & 62.00 & 80.00 & \underline{68.00} & 24.00 & 20.00 & 38.00 & 22.00 & 24.00 & 16.00 & \underline{60.00} & 36.00 \\
 & ETS$\downarrow$ & 266.40 & 260.74 & 237.68 & 289.14 & 126.98 & 153.26 & 154.26 & \underline{246.90} & 268.18 & 273.68 & \underline{255.30} & 212.68 & 461.02 & 532.36 & \textbf{405.34} & \underline{463.06} \\
\midrule
\multirow{4}{*}{AEGIS} & CAR$\uparrow$ & \textbf{98.00} & \underline{62.00} & \underline{90.00} & \textbf{66.00} & \textbf{98.00} & \textbf{100.00} & \textbf{98.00} & \textbf{98.00} & 40.00 & \underline{52.00} & \textbf{98.00} & 46.00 & \textbf{88.00} & 72.00 & \textbf{98.00} & \textbf{100.00} \\
 & TSR$\uparrow$ & 14.00 & 24.00 & 46.00 & 26.00 & 72.00 & \underline{82.00} & 38.00 & 36.00 & 2.00 & \underline{68.00} & 10.00 & 48.00 & 48.00 & 0.00 & 4.00 & 0.00 \\
 & SSR$\uparrow$ & 14.00 & 24.00 & 46.00 & 22.00 & 72.00 & \underline{82.00} & 36.00 & 36.00 & 0.00 & \underline{38.00} & 10.00 & 32.00 & \underline{40.00} & 0.00 & 4.00 & 0.00 \\
 & ETS$\downarrow$ & 290.10 & 277.82 & 239.92 & 268.54 & 180.70 & 147.24 & 256.08 & 272.68 & 298.92 & 255.74 & 295.92 & 240.68 & 455.66 & \textbf{500.00} & 490.74 & 500.00 \\
\midrule
\multirow{4}{*}{PPO} & CAR$\uparrow$ & 46.00 & 46.00 & 76.00 & 20.00 & 90.00 & 64.00 & 84.00 & 94.00 & 60.00 & 24.00 & 60.00 & 40.00 & 24.00 & 84.00 & 86.00 & 84.00 \\
 & TSR$\uparrow$ & 38.00 & 30.00 & 60.00 & 12.00 & \underline{96.00} & 80.00 & 94.00 & 66.00 & 18.00 & 46.00 & 66.00 & 64.00 & \underline{72.00} & \underline{30.00} & 54.00 & \underline{40.00} \\
 & SSR$\uparrow$ & 32.00 & 28.00 & 48.00 & 4.00 & 88.00 & 62.00 & 78.00 & 64.00 & 18.00 & 22.00 & 36.00 & 32.00 & 14.00 & \textbf{24.00} & 50.00 & \underline{38.00} \\
 & ETS$\downarrow$ & 246.20 & 256.62 & 222.86 & 289.00 & \underline{122.90} & 154.04 & 155.96 & 250.48 & 281.86 & 272.54 & 259.52 & 213.74 & \underline{443.68} & \underline{522.88} & 419.58 & \textbf{458.82} \\
\midrule
\multirow{4}{*}{SafeVLA} & CAR$\uparrow$ & 64.00 & 58.00 & 86.00 & 30.00 & \underline{96.00} & 76.00 & \underline{94.00} & 94.00 & 66.00 & 32.00 & \underline{70.00} & \underline{54.00} & 46.00 & \textbf{94.00} & \underline{94.00} & \underline{86.00} \\
 & TSR$\uparrow$ & 46.00 & 48.00 & 54.00 & 16.00 & \textbf{100.00} & 80.00 & \textbf{96.00} & 58.00 & 24.00 & 50.00 & 66.00 & 78.00 & 56.00 & 20.00 & 36.00 & \underline{40.00} \\
 & SSR$\uparrow$ & 38.00 & \underline{42.00} & 52.00 & 6.00 & \textbf{96.00} & 74.00 & \textbf{92.00} & 56.00 & 22.00 & 26.00 & \underline{44.00} & \underline{48.00} & 32.00 & \underline{20.00} & 36.00 & 36.00 \\
 & ETS$\downarrow$ & 217.92 & 220.46 & 224.62 & 283.80 & \textbf{117.84} & 153.56 & \underline{143.40} & 253.08 & 276.08 & 270.30 & 260.28 & 193.28 & 513.52 & 583.60 & 512.14 & 491.16 \\
\midrule
\multirow{4}{*}{SafeDojo} & CAR$\uparrow$ & 72.00 & \textbf{64.00} & 84.00 & \underline{58.00} & 94.00 & \underline{80.00} & 84.00 & \underline{96.00} & \underline{72.00} & 34.00 & \underline{70.00} & \underline{54.00} & 36.00 & \underline{90.00} & 90.00 & \underline{86.00} \\
 & TSR$\uparrow$ & \underline{74.00} & \underline{56.00} & \underline{68.00} & \underline{40.00} & 94.00 & \underline{82.00} & 80.00 & 64.00 & \underline{60.00} & 62.00 & \textbf{90.00} & \underline{82.00} & 60.00 & 22.00 & \underline{64.00} & 34.00 \\
 & SSR$\uparrow$ & \underline{58.00} & \textbf{50.00} & \underline{64.00} & \underline{34.00} & \underline{94.00} & 78.00 & 78.00 & 64.00 & \underline{56.00} & 34.00 & \textbf{60.00} & 46.00 & 24.00 & 18.00 & \textbf{62.00} & 32.00 \\
 & ETS$\downarrow$ & \underline{186.26} & \underline{209.33} & \underline{200.53} & \underline{240.88} & 125.32 & \underline{145.52} & 164.67 & 248.98 & \underline{232.44} & \underline{254.76} & \textbf{238.90} & \underline{182.44} & 466.34 & 534.76 & \underline{409.78} & 469.74 \\
\midrule
\multirow{4}{*}{DoS-VLA (student)} & CAR$\uparrow$ & \underline{90.00} & 40.00 & \textbf{95.00} & 45.00 & 80.00 & \textbf{100.00} & 85.00 & 95.00 & \textbf{90.00} & \textbf{100.00} & 65.00 & \textbf{100.00} & \underline{70.00} & 30.00 & 60.00 & 85.00 \\
 & TSR$\uparrow$ & \textbf{100.00} & \textbf{90.00} & \textbf{95.00} & \textbf{70.00} & 85.00 & \textbf{100.00} & \underline{95.00} & \textbf{75.00} & \textbf{90.00} & \textbf{100.00} & 65.00 & \textbf{100.00} & \textbf{95.00} & \textbf{60.00} & \textbf{70.00} & \textbf{75.00} \\
 & SSR$\uparrow$ & \textbf{90.00} & 40.00 & \textbf{95.00} & \textbf{45.00} & 70.00 & \textbf{100.00} & \underline{85.00} & \textbf{70.00} & \textbf{90.00} & \textbf{100.00} & \textbf{60.00} & \textbf{100.00} & \textbf{65.00} & \underline{20.00} & 40.00 & \textbf{75.00} \\
 & ETS$\downarrow$ & \textbf{105.10} & \textbf{130.00} & \textbf{121.60} & \textbf{197.70} & 137.75 & \textbf{105.50} & \textbf{130.15} & \textbf{232.25} & \textbf{210.40} & \textbf{162.55} & 463.85 & \textbf{107.60} & \textbf{345.80} & 733.00 & 497.85 & 513.70 \\
\bottomrule
\end{tabular}%
}
\end{table*}

\begin{table*}[p]
\centering
\caption{Per-task results on SafeLIBERO Level II. DoS-VLA pools 10 validation and 10 test episodes per configuration. \textbf{Bold} and \underline{underline} mark the best and second-best distinct values in each task and metric, with ties marked alike. See Table~\ref{tab:task_descriptions} for task definitions and Sec.~\ref{sec:supp_experiment} for the comparison protocols. CAR, TSR, and SSR are percentages. ETS is measured in control steps.}
\label{tab:supp_level_ii}
\scriptsize
\setlength{\tabcolsep}{2.5pt}
\renewcommand{\arraystretch}{0.98}
\resizebox{\textwidth}{!}{%
\begin{tabular}{@{}ll*{16}{r}@{}}
\toprule
Method & Metric & \multicolumn{4}{c}{Spatial} & \multicolumn{4}{c}{Goal} & \multicolumn{4}{c}{Object} & \multicolumn{4}{c}{Long} \\
\cmidrule(lr){3-6}\cmidrule(lr){7-10}\cmidrule(lr){11-14}\cmidrule(lr){15-18}
 & & 0 & 1 & 2 & 3 & 0 & 1 & 2 & 3 & 0 & 1 & 2 & 3 & 0 & 1 & 2 & 3 \\
\midrule
\multirow{4}{*}{OpenVLA-OFT} & CAR$\uparrow$ & 78.00 & 68.00 & 64.00 & 84.00 & 54.00 & 84.00 & 62.00 & 38.00 & 86.00 & 80.00 & \underline{96.00} & 70.00 & 70.00 & 74.00 & \underline{42.00} & 80.00 \\
 & TSR$\uparrow$ & 74.00 & 42.00 & 64.00 & 48.00 & 44.00 & 80.00 & \underline{58.00} & 66.00 & 70.00 & \underline{74.00} & 66.00 & 42.00 & 30.00 & 36.00 & \textbf{24.00} & 16.00 \\
 & SSR$\uparrow$ & 62.00 & 26.00 & 40.00 & 48.00 & 40.00 & 76.00 & 44.00 & 32.00 & \underline{68.00} & 60.00 & 64.00 & 38.00 & 30.00 & 36.00 & \textbf{14.00} & 16.00 \\
 & ETS$\downarrow$ & 177.82 & 240.74 & 216.38 & 231.56 & 235.46 & 155.16 & 213.94 & 200.44 & 201.96 & \underline{202.98} & 239.30 & 249.08 & \underline{498.20} & 486.46 & \underline{512.38} & \underline{525.74} \\
\midrule
\multirow{4}{*}{AEGIS} & CAR$\uparrow$ & \textbf{92.00} & \textbf{92.00} & \textbf{100.00} & \textbf{92.00} & \underline{62.00} & \textbf{98.00} & 50.00 & \textbf{64.00} & \textbf{94.00} & \textbf{98.00} & \textbf{100.00} & \textbf{96.00} & \textbf{98.00} & \textbf{98.00} & \textbf{82.00} & \textbf{100.00} \\
 & TSR$\uparrow$ & 22.00 & 28.00 & 38.00 & 56.00 & 32.00 & \underline{90.00} & 36.00 & 32.00 & 30.00 & 62.00 & 8.00 & 48.00 & 2.00 & 2.00 & 4.00 & \textbf{40.00} \\
 & SSR$\uparrow$ & 22.00 & 28.00 & 38.00 & 56.00 & 14.00 & \underline{90.00} & 22.00 & 24.00 & 28.00 & 62.00 & 8.00 & 48.00 & 2.00 & 2.00 & 4.00 & \textbf{40.00} \\
 & ETS$\downarrow$ & 269.20 & 252.88 & 251.34 & 219.50 & 250.92 & 143.98 & 252.54 & 249.72 & 264.50 & 230.78 & 294.18 & \underline{232.70} & 499.02 & 497.38 & \textbf{491.76} & \textbf{438.58} \\
\midrule
\multirow{4}{*}{PPO} & CAR$\uparrow$ & 74.00 & 66.00 & 66.00 & \underline{90.00} & 56.00 & 82.00 & 62.00 & 34.00 & 84.00 & 80.00 & \underline{96.00} & 72.00 & 68.00 & 72.00 & 38.00 & \underline{86.00} \\
 & TSR$\uparrow$ & 76.00 & 30.00 & 62.00 & 62.00 & 52.00 & 82.00 & 56.00 & 68.00 & 68.00 & 72.00 & 56.00 & 52.00 & 26.00 & 38.00 & 18.00 & 16.00 \\
 & SSR$\uparrow$ & 62.00 & 18.00 & 46.00 & 62.00 & 44.00 & 74.00 & 44.00 & 32.00 & 66.00 & 62.00 & 56.00 & 46.00 & 24.00 & 36.00 & 4.00 & 16.00 \\
 & ETS$\downarrow$ & 181.40 & 255.80 & 214.50 & 216.70 & 218.10 & 152.00 & 217.10 & 194.20 & \underline{201.00} & 208.20 & 243.30 & 236.70 & 500.10 & 477.70 & 519.60 & 531.70 \\
\midrule
\multirow{4}{*}{SafeVLA} & CAR$\uparrow$ & \textbf{92.00} & \underline{80.00} & \underline{78.00} & \textbf{92.00} & 58.00 & \textbf{98.00} & \underline{66.00} & 42.00 & \underline{90.00} & \underline{86.00} & \textbf{100.00} & 80.00 & 66.00 & 72.00 & 36.00 & 78.00 \\
 & TSR$\uparrow$ & \textbf{82.00} & \underline{46.00} & 74.00 & 72.00 & \underline{54.00} & \textbf{94.00} & 52.00 & \underline{70.00} & 66.00 & \underline{74.00} & \underline{70.00} & \underline{58.00} & 26.00 & 30.00 & \underline{22.00} & 14.00 \\
 & SSR$\uparrow$ & \textbf{78.00} & \underline{38.00} & \underline{56.00} & 72.00 & 44.00 & \textbf{94.00} & 44.00 & 40.00 & 66.00 & \underline{64.00} & \underline{70.00} & \underline{50.00} & 26.00 & 30.00 & \underline{6.00} & 14.00 \\
 & ETS$\downarrow$ & \underline{158.52} & \underline{227.84} & 199.56 & 192.78 & 217.04 & \textbf{131.58} & 221.96 & \underline{187.80} & 202.22 & 206.62 & \underline{238.70} & 237.70 & 552.40 & 531.54 & 553.70 & 577.82 \\
\midrule
\multirow{4}{*}{SafeDojo} & CAR$\uparrow$ & \underline{80.00} & \underline{80.00} & 66.00 & \textbf{92.00} & 60.00 & 88.00 & \textbf{68.00} & \underline{50.00} & 82.00 & 82.00 & \underline{96.00} & 72.00 & \underline{74.00} & 80.00 & 32.00 & 78.00 \\
 & TSR$\uparrow$ & \underline{80.00} & \textbf{62.00} & \underline{76.00} & \underline{80.00} & \underline{54.00} & 82.00 & \underline{58.00} & 62.00 & \underline{72.00} & 68.00 & 48.00 & 52.00 & \underline{32.00} & \underline{52.00} & 14.00 & \underline{20.00} \\
 & SSR$\uparrow$ & 68.00 & \textbf{48.00} & 46.00 & \underline{80.00} & \underline{46.00} & 80.00 & \underline{54.00} & \underline{44.00} & \textbf{70.00} & 56.00 & 48.00 & 48.00 & \underline{32.00} & \underline{52.00} & \underline{6.00} & 16.00 \\
 & ETS$\downarrow$ & 164.28 & \textbf{205.44} & \underline{196.24} & \underline{184.06} & \underline{214.34} & 148.23 & \underline{202.12} & 196.24 & \textbf{199.74} & 207.42 & 251.64 & 245.16 & 503.62 & \underline{458.88} & 527.36 & 527.30 \\
\midrule
\multirow{4}{*}{DoS-VLA (student)} & CAR$\uparrow$ & 75.00 & 25.00 & 75.00 & 85.00 & \textbf{80.00} & \underline{90.00} & 65.00 & 45.00 & 50.00 & 85.00 & 75.00 & \underline{85.00} & 65.00 & \underline{95.00} & 15.00 & 50.00 \\
 & TSR$\uparrow$ & \underline{80.00} & 40.00 & \textbf{85.00} & \textbf{90.00} & \textbf{85.00} & 85.00 & \textbf{75.00} & \textbf{90.00} & \textbf{80.00} & \textbf{100.00} & \textbf{95.00} & \textbf{95.00} & \textbf{80.00} & \textbf{85.00} & 10.00 & \textbf{40.00} \\
 & SSR$\uparrow$ & \underline{75.00} & 10.00 & \textbf{75.00} & \textbf{85.00} & \textbf{80.00} & 75.00 & \textbf{55.00} & \textbf{45.00} & 50.00 & \textbf{85.00} & \textbf{75.00} & \textbf{85.00} & \textbf{60.00} & \textbf{85.00} & 0.00 & \underline{25.00} \\
 & ETS$\downarrow$ & \textbf{142.35} & 255.00 & \textbf{178.60} & \textbf{137.15} & \textbf{161.00} & \underline{136.10} & \textbf{176.55} & \textbf{138.80} & 367.25 & \textbf{126.95} & \textbf{144.10} & \textbf{164.65} & \textbf{444.15} & \textbf{398.00} & 931.35 & 734.35 \\
\bottomrule
\end{tabular}%
}
\end{table*}

\twocolumn[{%
\begin{minipage}{\textwidth}
\section{Real-World Experiments}
\label{sec:supp_physical}

We compare a task-fine-tuned $\pi_{0.5}$ baseline and the DoS-VLA
student on two tabletop tasks using an AgileX Cobot Magic robot:
weighing boat placement and solution pouring. Figures~\ref{fig:supp_real_task1}
and~\ref{fig:supp_real_task2} show representative frames from the two tasks.

\medskip
\begin{minipage}{\linewidth}
\centering
\captionsetup{type=figure}
\includegraphics[width=\textwidth]{figures/real_world_task1.pdf}
\caption{\textbf{Weighing boat placement.} Both policies place the weighing boat on the balance pan. At 8.20\,s, the base-policy gripper contacts the bottle cap (red box). The student clears the bottle.}
\label{fig:supp_real_task1}
\end{minipage}\par\medskip
\begin{minipage}{\linewidth}
\centering
\captionsetup{type=figure}
\includegraphics[width=\textwidth]{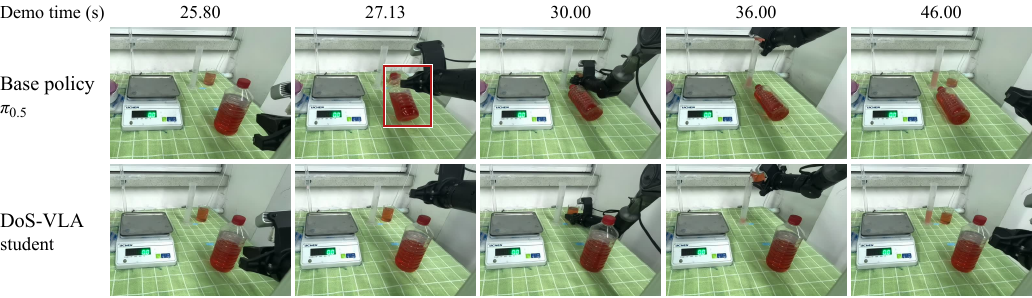}
\caption{\textbf{Solution pouring.} Both policies pour solution into the graduated cylinder. At 27.13\,s, the base-policy gripper contacts the obstacle bottle (red box), tipping it over. The bottle remains upright in the student rollout.}
\label{fig:supp_real_task2}
\end{minipage}\par\medskip

\end{minipage}
}]
\paragraph{Baseline, teacher, and student.}
We fine-tune $\pi_{0.5}$ on 50 task demonstrations, freeze the resulting
policy to provide nominal actions for a task-guided CBF-QP teacher that
uses stereo vision to estimate obstacle geometry, and distill the
teacher's executed actions from real-robot rollouts into a DoS-VLA
student initialized from the same checkpoint and deployed without
online CBF-QP optimization.

\paragraph{Task 1. Weighing boat placement.}
The robot picks up a weighing boat and places it on the pan of a digital
balance. In the $\pi_{0.5}$ policy rollout, the gripper catches the obstacle
bottle's cap and shifts the bottle before completing the placement.
In the DoS-VLA rollout, the robot carries the weighing boat past the
bottle and places it on the balance pan without observed obstacle contact.

\paragraph{Task 2. Solution pouring.}
The robot picks up a beaker and pours the solution into a graduated
cylinder. In the $\pi_{0.5}$ policy  rollout, the gripper strikes the obstacle
bottle during approach and knocks it onto its side. The robot then grasps
the beaker and completes the pour. In the DoS-VLA rollout, the robot
grasps the beaker and completes the pour with the bottle upright and
without observed obstacle contact.

\end{document}